\documentclass[lettersize,journal]{IEEEtran}
\usepackage{amsmath,amsfonts}
\usepackage{array}
\usepackage[caption=false,font=normalsize,labelfont=sf,textfont=sf]{subfig}
\usepackage{textcomp}
\usepackage{stfloats}
\usepackage{url}
\usepackage{verbatim}
\usepackage{graphicx}
\usepackage{cite}
\usepackage{booktabs}
\usepackage{multirow}
\usepackage{makecell}
\usepackage{tabularx}
\usepackage{pifont}
\usepackage[table]{xcolor}
\usepackage[letterpaper,left=0.78in,right=0.78in,top=0.80in,bottom=0.80in]{geometry}
\usepackage{hyperref}

\newcommand{\cmark}{\ding{51}}
\newcommand{\xmark}{\ding{55}}
\newcolumntype{Y}{>{\raggedright\arraybackslash}X}
\newcommand{\Bzero}{B, $k=0$}
\newcommand{\Ball}{B, $k=\mathrm{all}$}
\newcommand{\Azero}{A, $k=0$}
\newcommand{\Aall}{A, $k=\mathrm{all}$}
\newcommand{\trialpair}[2]{#1/#2}
\newcommand{\trialscores}[2]{\shortstack[c]{#1\\[-1pt]#2}}
\begin{document}

\title{Can Multimodal Large Language Models Empathize with You? A Physiology-Oriented, Privacy-Preserving Benchmark for Empathy Accuracy}

\author{Jinhao Song,Shan Liang,Yiqun Yue,Zhuhuayang Zhang,Zewei Li{}
\thanks{All authors are with the Academy of Artificial Intelligence and Advanced Technology (AIAT), Xi'an Jiaotong-Liverpool University, Suzhou 215123, China}
\thanks{Corresponding author: Shan Liang (e-mail:Shan.Liang@xjtlu.edu.cn).}}


\maketitle

\begin{abstract}
Multimodal large language models (MLLMs) are increasingly deployed as empathetic agents in companionship and psychological support. However, generating warm and supportive responses does not necessarily imply an accurate understanding of how a person actually feels. Existing empathy evaluations largely rely on explicit facial expressions and behavioral cues, while treating predefined answers as ground truth. This raises a fundamental yet underexplored question: when a person’s face is not visible, can MLLMs accurately infer their internal affective state from the surrounding context? To investigate this question, we introduce PhysioToM, a hierarchical benchmark grounded in the empathic accuracy paradigm. PhysioToM integrates eight public datasets with a newly collected stimulus–response dataset and evaluates three complementary capabilities: perception, reasoning, and attribution. We further propose PACE, a reinforcement learning approach that uses verifiable intermediate mental states as process rewards. Extensive experiments reveal that the empathic capabilities of existing MLLMs remain largely confined to surface-level contextual understanding. By contrast, Theory-of-Mind-guided chain-of-thought reasoning and PACE substantially improve their performance on tasks requiring deeper empathy. Our work provides the community with a systematic framework for evaluating and enhancing physiologically grounded empathic understanding, while offering a viable path toward more privacy-preserving empathetic MLLMs. Our code and datasets are publicly available at \url{https://github.com/SLLMLab/physiotom}.
\end{abstract}


\section{Introduction}
\IEEEPARstart{P}{sychological} research commonly conceptualizes empathy along three core dimensions: cognitive empathy, the ability to understand others’ internal affective states; affective empathy, the capacity to resonate with their emotions; and the concern and prosocial tendencies that arise from such understanding and resonance~\cite{decety2004empathy,zaki2012neuroscience}. For affective interactive systems, cognitive empathy provides a critical foundation for the latter two. Without accurately inferring users’ genuine experiences, even seemingly comforting and supportive responses may fail to address their actual needs. To quantify cognitive empathy, psychological research has introduced the concept of empathic accuracy, which measures how accurately an observer understands another person’s internal experience by comparing the observer’s inference of the target’s emotional state with the target’s self-reported feelings~\cite{ickes1990naturalistic,zaki2008takes}.

\begin{figure}[t]
    \centering
    \includegraphics[width=\linewidth]{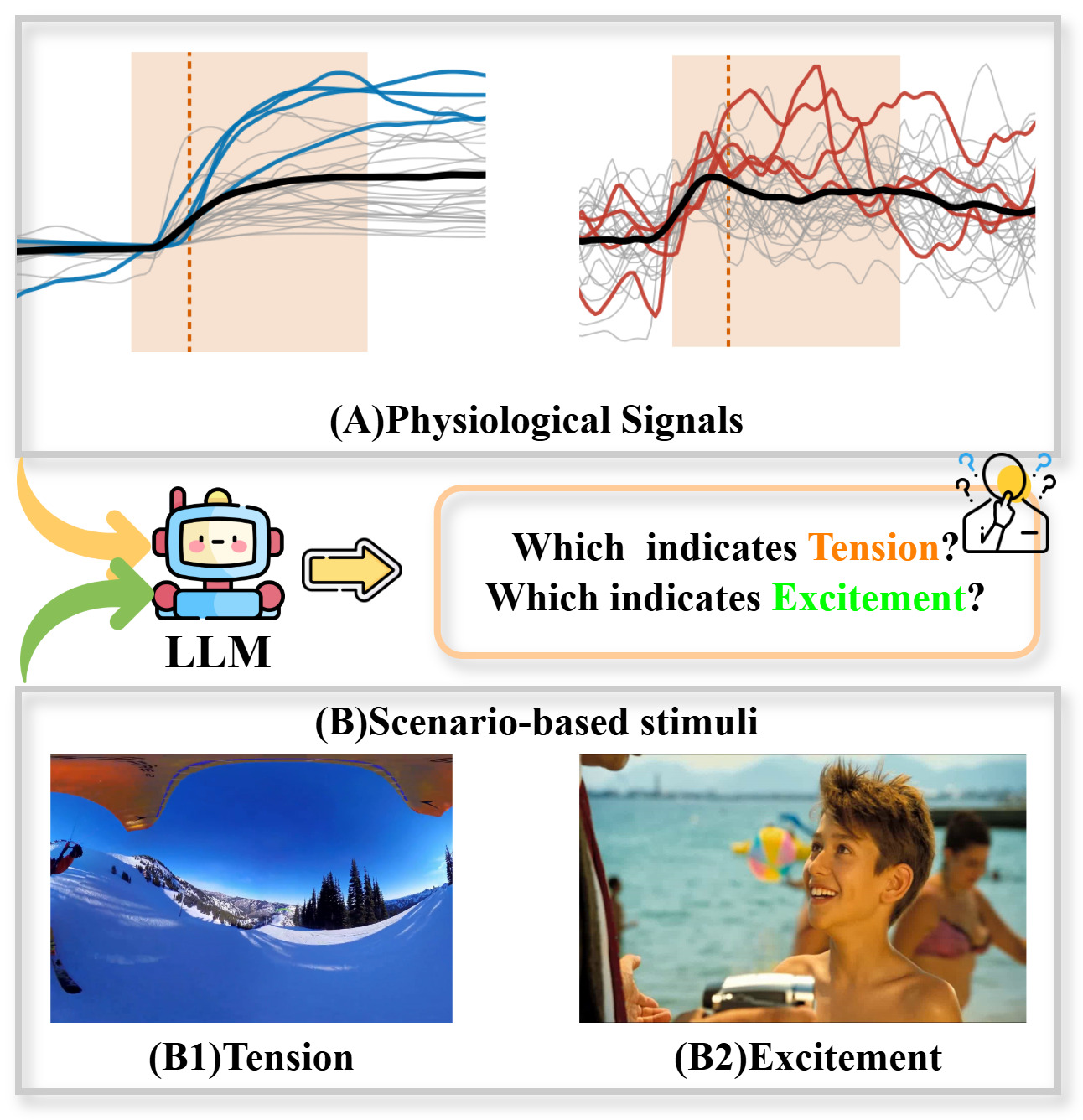}
    \caption{Identical physiological signal variations can elicit distinct affective states depending on the underlying contextual stimuli.}
    \label{fig:single_col}
\end{figure}

Meanwhile, multimodal large language models (MLLMs) are increasingly serving as empathetic agents in human–AI interactions~\cite{sharma2023humanai}. In applications such as healthcare consultation, model-generated responses can even receive higher empathy ratings than those written by human physicians~\cite{ayers2023physician}. MLLMs have also demonstrated emerging capabilities in perceiving external stimuli, performing linguistic reasoning, and reasoning about others’ mental states through a rudimentary Theory of Mind (ToM)~\cite{cheng2024emotionllama,jin2024mmtomqa}. Nevertheless, existing benchmarks capture only isolated aspects of empathy and therefore fail to provide a comprehensive evaluation of empathic reasoning in real-world settings:
\begin{itemize}
    \item Text-based empathy benchmarks for LLMs primarily evaluate emotion recognition from textual scenarios or the generation of empathetic responses, abstracting away from real-world multimodal stimuli and individuals’ physiological states~\cite{huang2024emotionbench,rashkin2019empatheticdialogues}.
    \item Conventional physiological computing benchmarks focus mainly on signal classification accuracy while neglecting the semantic content of participants’ subjective experiences~\cite{koelstra2012deap,soleymani2012mahnob}.
    \item Existing multimodal physiological benchmarks are largely restricted to facial expressions and overt behaviors. They typically omit the contextual stimuli that elicit emotions and may introduce substantial privacy risks~\cite{li2023reactionet,zhao2026reactionbench}~\cite{acquisti2014faceprivacy}.
\end{itemize}

To address these limitations, we introduce PhysioToM, a hierarchical benchmark organized around three progressively demanding stages of cognitive empathy. Task 1: Perception. This task evaluates a model’s low-level perception of physiological signals, its ability to invoke relevant physiological knowledge, and its capacity for basic affective inference. It provides the shared foundation for the two subsequent reasoning tasks. Task 2: Reasoning (Empathic Inference). Given an eliciting stimulus—represented by eight keyframes with the title when available, or by textual context when frames are unavailable—and the target individual’s physiological signals, the model is required to infer the individual’s subjective valence, arousal, and discrete emotion category. The participant’s own self-report serves as the ground truth~\cite{ickes1990naturalistic,zaki2008takes}. To disentangle population-level priors from individual-specific information~\cite{cronbach1955processes,biesanz2010social}, this task is divided into two tracks. Track A provides the model with responses from other viewers and examines whether it can move beyond the population norm to capture individual differences. Track B withholds the current stimulus's population norm. Each track additionally includes two settings: one without access to the target individual’s historical reports and another providing their reports for other clips. Both settings use participant-specific physiological preprocessing. Task 3: Attribution (Affective Attribution). Given a 16-second sequence of a participant’s physiological responses, the model must identify, from four candidate video clips, the excerpt presented during the recorded physiological window. The ground truth is determined directly from synchronized multimodal recordings.

Our study investigates four progressively deeper research questions: RQ1: Can PhysioToM effectively distinguish individual-level empathy from context-level empathy? More specifically, do subjective reports contain individual-specific information that cannot be explained solely by external context but can be reflected in physiological signals? RQ2: Can existing MLLMs effectively interpret physiological signals and accurately understand individuals’ internal experiences through both affective inference and affective attribution? RQ3: How do physiological signal representations, individual histories, and population norms influence the mechanisms underlying models’ empathic decisions? RQ4: Can model training and multi-level reasoning interventions improve empathic accuracy, and what are the primary bottlenecks limiting the upper bound of model performance?

Our main contributions are as follows:

\begin{itemize}
    \item Benchmark Construction (PhysioToM): We introduce a hierarchical benchmark spanning physiological perception, affective inference, and affective attribution, with systematically defined input formats, sources of ground truth, and evaluation metrics for each task.
    \item Systematic Empirical Evaluation: We show that the empathic capabilities of current MLLMs remain largely confined to context-level understanding. Their empathic reasoning does not consistently improve with model scale; when eliciting stimuli are already available, incorporating physiological signals can instead degrade performance; and their attribution accuracy remains close to the random baseline.
    \item Diagnostic Analysis: We examine sensitivity to the normalization of physiological evidence and observe nearly constant physiological token representations in the score-supervised configuration tested here.
    \item Method (PACE): We introduce a Theory-of-Mind-inspired reasoning and reinforcement learning framework.
\end{itemize}

\section{Related Work}

\textbf{Empathy Computing and Theory-of-Mind Evaluation.} Existing text-based empathy benchmarks suggest that responses generated by LLMs often receive higher empathy ratings than human-written responses~\cite{ayers2023physician}. However, these benchmarks typically rely on predefined responses or population-level annotations~\cite{rashkin2019empatheticdialogues,sabour2024emobench} and lack reactions collected from real individuals. Consequently, they primarily assess whether a response conforms to population-level norms of empathic appropriateness. Similarly, existing multimodal affective benchmarks~\cite{cheng2024emotionllama,lian2025affectgpt} and Theory-of-Mind (ToM) benchmarks~\cite{jin2024mmtomqa} largely rely on overt modalities or majority-vote labels, overlooking the self-reports and individual-specific components emphasized by the psychological construct of empathic accuracy~\cite{zaki2008takes,biesanz2010social}. HitEmotion introduces a three-level cognitive task hierarchy and a ToM-based reinforcement learning method, TMPO~\cite{luo2026cognitivecompass}. Nevertheless, it still depends on overt modalities and lacks ground-truth annotations for intermediate mental states, requiring rewards to be constructed through keyword matching and LLM-as-a-judge evaluation. Building on its reasoning-chain design and two-stage training paradigm, we transform intermediate mental states—including contextual norms, physiological readings, and the direction of individual deviations—into objectively verifiable supervision signals. Specifically, we use contact-based physiological signals as the sole source of individual-specific response information, characterize contextual norms through population feedback, and model familiarity using individuals’ historical ratings. This formulation enables a systematic evaluation of empathic accuracy at the individual level.

\textbf{Affective Modeling with Contact-Based Physiological Signals.} Conventional physiological affect classifiers typically extract temporal and spectral features from datasets such as DEAP and MAHNOB-HCI~\cite{koelstra2012deap,soleymani2012mahnob}, while more recent deep learning models additionally incorporate stimulus-specific branches~\cite{chen2026dthformer}. However, when the same stimuli are shared across training and test sets, models can easily exploit shortcuts by memorizing stimulus–emotion associations. Our results in Sec.~\ref{sec:rq1} further demonstrate that population norms alone can match the performance of such models. Recent studies have explored serializing sensor measurements into textual prompts for LLMs~\cite{kim2024healthllm}, but their performance remains substantially below that of conventional classifiers~\cite{li2026hearts}. Other approaches connect LLMs to sensor encoders trained with label supervision. These methods generally model physiological signals in isolation from the contexts that elicit them. In Sec.~\ref{sec:rq4}, we further show that when external stimulus information is simultaneously available, the physiological tokens in the tested score-supervised configuration vary little across inputs.

\begin{table*}[t]
    \centering
    \caption{
        Comparison of PhysioToM with existing datasets and benchmarks.
    }
    \label{tab:resource_comparison}
    \setlength{\tabcolsep}{3.2pt}
    \renewcommand{\arraystretch}{1.15}
    \scriptsize

    \begin{tabularx}{\textwidth}{
        @{}
        >{\raggedright\arraybackslash}p{2.05cm}
        >{\raggedright\arraybackslash}p{2.65cm}
        >{\raggedright\arraybackslash}X
        >{\raggedright\arraybackslash}p{1.55cm}
        >{\raggedright\arraybackslash}p{1.95cm}
        c
        >{\centering\arraybackslash}p{1.15cm}
        c
        c
        @{}
    }
        \toprule
        \textbf{Category}
        & \textbf{Resource}
        & \textbf{Response Signal}
        & \textbf{Context Given to Model}
        & \textbf{Ground Truth}
        & \makecell{\textbf{Model}\\\textbf{Evaluation}}
        & \makecell{\textbf{Affective}\\\textbf{Inference}}
        & \makecell{\textbf{Affective}\\\textbf{Attribution}}
        & \makecell{\textbf{Distinctive}\\\textbf{Accuracy}} \\
        \midrule

        \multirow{3}{=}{Text-based LLM empathy}
        & EmpatheticDialogues \cite{rashkin2019empatheticdialogues}
        & None
        & Textual description
        & Predefined answers or population labels
        & \cmark & Context only & \xmark & \xmark \\

        & EmoBench \cite{sabour2024emobench}
        & None
        & Textual description
        & Predefined answers or population labels
        & \cmark & Context only & \xmark & \xmark \\

        & EQ-Bench \cite{paech2023eqbench}
        & None
        & Textual description
        & Predefined answers or population labels
        & \cmark & Context only & \xmark & \xmark \\
        \midrule

        \multirow{4}{=}{Physiological affect datasets}
        & DEAP \cite{koelstra2012deap}
        & Contact-based physiology and other modalities
        & None
        & Participant self-reports
        & \xmark & \xmark & \xmark & \xmark \\

        & MAHNOB-HCI \cite{soleymani2012mahnob}
        & Contact-based physiology and other modalities
        & None
        & Participant self-reports
        & \xmark & \xmark & \xmark & \xmark \\

        & AMIGOS \cite{mirandacorrea2021amigos}
        & Contact-based physiology and other modalities
        & None
        & Participant self-reports
        & \xmark & \xmark & \xmark & \xmark \\

        & CASE \cite{sharma2019case}
        & Contact-based physiology and other modalities
        & None
        & Participant self-reports
        & \xmark & \xmark & \xmark & \xmark \\
        \midrule

        \multirow{3}{=}{Physiological benchmarks for LLMs}
        & Health-LLM \cite{kim2024healthllm}
        & Contact-based physiological signals
        & None
        & Dataset labels
        & \cmark & \xmark & \xmark & \xmark \\

        & HeaRTS \cite{li2026hearts}
        & Contact-based physiological signals
        & None
        & Dataset labels
        & \cmark & \xmark & \xmark & \xmark \\

        & PhysioEmoLLM-Bench
        & Contact-based physiological signals
        & None
        & Dataset labels
        & \cmark & \xmark & \xmark & \xmark \\
        \midrule

        \multirow{2}{=}{Affective MLLMs}
        & Emotion-LLaMA \cite{cheng2024emotionllama}
        & Target facial and vocal expressions
        & Video
        & Population labels
        & \cmark & \xmark & \xmark & \xmark \\

        & AffectGPT \cite{lian2025affectgpt}
        & Target facial and vocal expressions
        & Video
        & Population labels
        & \cmark & \xmark & \xmark & \xmark \\
        \midrule

        \multirow{2}{=}{Stimulus-elicited affect modeling}
        & VCE \cite{mazeika2022vce}
        & None
        & Video stimulus
        & Viewer reports
        & \xmark & Stimulus only & \xmark & \xmark \\

        & StimuVAR \cite{guo2025stimuvar}
        & None
        & Video stimulus
        & Viewer reports
        & \cmark & Stimulus only & \xmark & \xmark \\
        \midrule

        Stimulus--response matching
        & ReactionBench \cite{zhao2026reactionbench}
        & Facial expressions and overt behaviors in reaction videos
        & Video stimulus
        & Third-party intensity ratings and temporal alignment
        & \cmark & \xmark & \cmark & \xmark \\
        \midrule

        \rowcolor{gray!12}
        \textbf{Ours}
        & \textbf{PhysioToM}
        & \textbf{Contact-based physiological signals}
        & \textbf{Eight keyframes or title}
        & \textbf{Participant self-reports and temporal alignment}
        & \cmark & \cmark & \cmark & \cmark \\

        \bottomrule
    \end{tabularx}
\end{table*}

\section{Benchmark}
\label{sec:benchmark}

PhysioToM draws on eight public datasets listed in Table~\ref{tab:datasets}.
Figure~\ref{fig:benchmark_tasks} summarizes the tasks and their supervision.

\subsection{Task Design and Definitions}
\label{sec:task_definition}

For participant $p$ viewing stimulus $s$, $x_{p,s}$ denotes the contact
physiology and $y_{p,s}$ denotes self-reported valence or arousal on a
1--9 scale, or an emotion label. The context $C_s$ contains eight
uniformly sampled chronological frames and the title when available.
Textual context serves trials or models without frames. Inputs exclude
audio and target-participant facial, vocal, and behavioral recordings.

\subsubsection{Task 1: Physiological Perception}
\label{sec:task1}

Task~1 presents 30-second physiological windows, with a baseline where
specified. Physiological-knowledge questions are text-only, and stimulus
context is withheld throughout.

\paragraph{1a: Signal Perception}
The model identifies signal level relative to baseline, trends, and
local events. Deterministic signal processing supplies unambiguous
answers across 13 question types.

\paragraph{1b: Physiological Knowledge}
The model predicts signal changes associated with emotions. Targets come
from meta-analytic effects~\cite{siegel2018fingerprints} whose confidence intervals exclude zero.

\paragraph{1c: Affective Inference}
The model compares two windows from the same participant for valence or
arousal, or predicts one of seven emotion categories. Participant
self-reports ground affective judgments~\cite{ickes1990naturalistic,zaki2008takes}, and dataset labels ground
questions about elicitation or experimental condition.

\paragraph{1d: Reading-Based Affective Inference}
The same questions use structured readings of baseline-relative level,
trend, and timestamped events in place of raw signals.

Set-valued questions accept multiple emotions. Self-reports cover the
observed labels, and the complete set of plausible emotions remains
unobserved. Counterfactual questions compare a window with an edit to one
physiological factor. We macro-average accuracy across question types
with prescribed answers and use the remaining edits to probe preferences.

\subsubsection{Task 2: Empathic Reasoning}
\label{sec:task2}

Task~2 uses a clip-level trial $(p,s)$ as the basic evaluation unit. The 
model prediction is defined as

\begin{equation}
\hat{y}_{p,s}
=
f\left(
C_s,\,
R(x_{p,s}),\,
[n_s^{-p}],\,
[H_p^k]
\right),
\label{eq:empathic_reasoning}
\end{equation}

Here, $R$ gives Level~1d readings for the final 30 seconds, and
$n_s^{-p}$ is the mean valence and arousal and the emotion-label
distribution of other viewers of $s$ in the same dataset. The history
$H_p^k$ pairs each of the participant's reports for other clips with
that clip's other-viewer average. Brackets denote optional inputs.

Track~A supplies the current-stimulus norm and Track~B withholds it.
Within each track, $k=0$ omits rating history and $k=\mathrm{all}$
supplies the available history. Both settings use session-level
physiological preprocessing (Sec.~\ref{sec:physio_preprocessing}).

We binarize valence and arousal at 5. A discrete emotion prediction
must match the reported class on MAHNOB-HCI~\cite{soleymani2012mahnob} or any reported class on
AMIGOS~\cite{mirandacorrea2021amigos}.

The primary metric for valence and arousal is accuracy against the target 
participant's self-report:

\begin{equation}
\mathrm{Acc}
=
\frac{1}{N}
\sum_{(p,s)}
\mathbf{1}
\left\{
\mathbf{1}\!\left(\hat{y}_{p,s}\geq 5\right)
=
\mathbf{1}\!\left(y_{p,s}\geq 5\right)
\right\},
\label{eq:task2_accuracy}
\end{equation}

where $\mathbf{1}\{\cdot\}$ denotes the indicator function.

\paragraph{Self-Report-Grounded Evaluation Protocol and Diagnostic Metrics.}
\label{sec:self_report_protocol}

Other viewers' ratings provide a diagnostic norm for separating
individual predictions from stimulus-level agreement~\cite{cronbach1955processes,biesanz2010social}.

\paragraph{Disagreement-Subset Accuracy}
We score only trials where the target and the norm fall on opposite
sides of the decision threshold. A norm-following predictor receives
zero accuracy on this subset.

\paragraph{Meaningful Disagreement}
We further restrict disagreement trials to those where the target and
the norm each lie at least one point from the scale midpoint.

\paragraph{Individual Correlation.}
We define individual correlation as

\begin{equation}
r_{\mathrm{ind}}
=
\operatorname{corr}
\left(
\hat{y}-n,\,
y-n
\right),
\label{eq:individual_correlation}
\end{equation}

Here $n=n_s^{-p}$. The correlation uses valid predictions and defaults
to zero for a constant residual or fewer than three valid trials.
Subtracting the same estimated norm can induce correlation for
stimulus-only predictors~\cite{archie1981coupling}, so we interpret this measure alongside
comparison systems and input controls. Let $S$ be the evaluation set
and $S'\subseteq S$ the trials with valid predictions. Define

\begin{equation}
\Delta\hat{y}_i=\hat{y}_i-n_i,
\qquad
\Delta y_i=y_i-n_i.
\label{eq:individual_residuals}
\end{equation}

\begin{equation}
r_{\mathrm{ind}}
=
\begin{cases}
\operatorname{corr}_{i\in S'}
(\Delta\hat{y}_i,\Delta y_i),
&
\substack{
|S'|\geq 3,\\
\operatorname{Var}_{i\in S'}
(\Delta\hat{y}_i)>0,\\
\operatorname{Var}_{i\in S'}
(\Delta y_i)>0
},
\\[6pt]
0,
& \text{otherwise}.
\end{cases}
\label{eq:individual_correlation_formal}
\end{equation}

\paragraph{False-Deviation Rate.}
The false-deviation rate (FD) is the proportion of all evaluation trials 
in which the model predicts a class different from that implied by the 
population norm and the resulting prediction is incorrect:

\begin{equation}
\mathrm{FD}
=
\frac{1}{|S|}
\sum_{i\in S}
\mathbf{1}
\left\{
c(\hat{y}_i)\neq c(n_i)
\ \land\
c(\hat{y}_i)\neq c(y_i)
\right\},
\label{eq:false_deviation}
\end{equation}

where

\begin{equation}
c(x)=\mathbf{1}\{x\geq 5\}.
\label{eq:binarization}
\end{equation}

FD uses all trials. For binary predictions, it measures erroneous
changes to a norm-based decision when the participant agrees with
the norm. Let $\pi_{\mathrm{dis}}$ be the disagreement fraction and
$\mathrm{Acc}_{\mathrm{dis}}$ accuracy on that subset. On a common
set of binary predictions,

\begin{equation}
\mathrm{Acc}
=
(1-\pi_{\mathrm{dis}})
-
\mathrm{FD}
+
\pi_{\mathrm{dis}}\mathrm{Acc}_{\mathrm{dis}}.
\label{eq:accuracy_decomposition}
\end{equation}

Since $1-\pi_{\mathrm{dis}}$ is the norm's accuracy, the gain from
correcting disagreements and the cost of incorrect changes give

\begin{equation}
\mathrm{Acc}
-
(1-\pi_{\mathrm{dis}})
=
\pi_{\mathrm{dis}}\mathrm{Acc}_{\mathrm{dis}}
-
\mathrm{FD}.
\label{eq:accuracy_gain_decomposition}
\end{equation}

The conditional error rate among changes to the norm is

\begin{equation}
\mathrm{FD}_{\mathrm{cond}}
=
\frac{\mathrm{FD}}{D},
\label{eq:conditional_false_deviation}
\end{equation}

Here $D>0$ is the fraction of trials on which the model changes the
norm's decision. For discrete emotion, FD uses all trials with emotion
labels. A false deviation is a prediction outside both the norm's modal
class and the participant's reported set. Missing predictions count as
false deviations. The binary decomposition applies to valence and arousal.

\subsubsection{Task 3: Affective Attribution}
\label{sec:task3}

For a population response event $e$, the model receives a 16-second
physiological window $B_{p,e}$ and eight keyframes for each of four
candidate clips $S_1,\ldots,S_4$. Candidates have no title or audio.
The window contains raw HR and EDA, or HR and four facial EMG channels
for AVDOS-VR.

\paragraph{Q1: Stimulus Attribution.}
The model selects the excerpt presented during the recorded window:

\begin{equation}
\hat{c}_{p,e}
=
f\left(
B_{p,e},S_1,\ldots,S_4
\right)
\in
\{A,B,C,D\}.
\label{eq:stimulus_attribution}
\end{equation}

The corresponding accuracy is

\begin{equation}
\mathrm{Acc}_{Q1}
=
\frac{1}{N}
\sum_{(p,e)}
\mathbf{1}\{\hat{c}_{p,e}=c_{p,e}\}.
\label{eq:q1_accuracy}
\end{equation}

\paragraph{Q2: Affective Inference.}
The model predicts the participant's valence, arousal, and emotion
where available. CASE, CEAP-360VR, and AVDOS-VR~\cite{sharma2019case,xue2023ceap360vr,gnacek2024avdosvr} use the mean continuous
rating within the 16-second window. MAHNOB-HCI uses the participant's
film-level report. Binary ratings use the same threshold as Task~2.
The synchronized stimulus record supplies the Q1 label directly.

\paragraph{Balanced Candidate Construction}
Each clip contains a group response event at a distinct relative
position. The design makes event presence alone uninformative and
tests whether the model can align the target response with a candidate
clip. Sec.~\ref{sec:rq3} examines residual visual and option-position
cues.

\paragraph{Relationship Between Tasks}
Task~2 predicts affect with the stimulus supplied. Task~3 recovers
the synchronized stimulus and predicts affect. Sec.~\ref{sec:rq2}
reports the association between the two Task~3 outcomes.

\subsection{Data Sources and Preprocessing}
\label{sec:data_sources}

\begin{table*}[t]
    \centering
    \caption{
        Datasets included in the reported PhysioToM evaluation.
    }
    \label{tab:datasets}
    \setlength{\tabcolsep}{3pt}
    \renewcommand{\arraystretch}{1.15}
    \scriptsize

    \begin{tabularx}{\textwidth}{
        @{}
        >{\raggedright\arraybackslash}p{1.75cm}
        >{\raggedright\arraybackslash}p{2.05cm}
        c
        >{\raggedright\arraybackslash}X
        >{\raggedright\arraybackslash}X
        >{\raggedright\arraybackslash}X
        >{\centering\arraybackslash}p{1.15cm}
        @{}
    }
        \toprule
        \textbf{Dataset}
        & \makecell[l]{\textbf{Participants}\\$\boldsymbol{\times}$ \textbf{Stimuli}}
        & \textbf{Trials}
        & \textbf{Core Contact-Based Signals}
        & \textbf{Stimulus Given to the Model}
        & \textbf{Target-Participant Labels}
        & \textbf{Tasks} \\
        \midrule

        MAHNOB-HCI \cite{soleymani2012mahnob} 
        & $27 \times 20$ film clips
        & 527
        & HR (ECG), EDA, respiration, and skin temperature
        & Eight keyframes
        & Seven emotion categories; valence and arousal
        & 1, 2, 3 \\

        CASE \cite{sharma2019case}
        & $30 \times 8$ film clips
        & 240
        & HR (ECG), EDA, facial EMG, trapezius EMG, and others
        & Eight keyframes; available for six of the eight clips
        & Continuous valence and arousal
        & 1, 2, 3 \\

        AMIGOS \cite{mirandacorrea2021amigos}
        & $40 \times 16$ short videos
        & 629
        & HR (ECG) and EDA
        & Eight keyframes for four clips; titles for the remaining clips
        & Multi-label emotions; valence and arousal
        & 1, 2 \\

        DEAP \cite{koelstra2012deap}
        & $32 \times 40$ music videos
        & 1,280
        & HR (PPG), EDA, respiration, skin temperature, and EMG
        & Video title and artist
        & Valence and arousal
        & 1, 2 \\

        POPANE \cite{behnke2022popane}
        & $599 \times 21$ films
        & 2,784
        & HR (ECG), EDA, blood pressure, and cardiac output
        & Title and scene description
        & Continuous affect ratings and elicitation category
        & 1 \\

        WESAD \cite{schmidt2018wesad}
        & $15 \times 3$ experimental conditions
        & 45
        & HR (ECG), EDA, respiration, skin temperature, and EMG
        & Experimental condition
        & Experimental condition
        & 1 \\

        CEAP-360VR \cite{xue2023ceap360vr}
        & $32 \times 8$ $360^\circ$ videos
        & 256
        & HR, EDA, and wrist temperature
        & Eight equirectangular panoramic frames and the title
        & Continuous valence and arousal
        & 2, 3 \\

        AVDOS-VR \cite{gnacek2024avdosvr}
        & $37 \times 30$ short videos
        & 1,110
        & HR (PPG) and four facial EMG sites
        & Eight keyframes
        & Continuous valence and arousal
        & 2, 3 \\

        \bottomrule
    \end{tabularx}
\end{table*}

\paragraph{Preprocessing.}
\label{sec:physio_preprocessing}
We resample all signals to $4\,\mathrm{Hz}$ and compute participant-level
readings. MAHNOB-HCI uses a 30-second prestimulus baseline and DEAP uses
the fixation baseline. CASE, AMIGOS, CEAP-360VR, and AVDOS-VR use the median participant
window mean as baseline. Standardized
readings use the standard deviation of clip-window means over the
session, including the current trial.

\subsection{Evaluation-Set Construction}
\label{sec:evaluation_set}

Figure~\ref{fig:benchmark_tasks} summarizes the evaluation units.
Renderings and input settings can reuse the same question or trial.

\paragraph{Task 1}
The 10,200 base questions comprise 4,674 perception, 53 knowledge,
3,341 affective-inference, and 2,132 counterfactual questions. Level~1d
reuses Level~1c items. We render inference and editing questions as text
sequences, plots, feature summaries, and structured readings.
References include chance, the majority class, physiological rules,
and supervised models with subject-wise cross-validation.

\paragraph{Task 2}
The 2,762 evaluation trials comprise 1,396 film trials and 1,366 VR
trials. DEAP supplies training data. Intervention analysis uses 865
film trials with frames, split into 136 MAHNOB-HCI development trials
and 729 report trials (391 MAHNOB-HCI, 180 CASE, and 158 AMIGOS).
VR trials serve as held-out evaluation data.

The split crosses four participant groups with two stimulus halves.
MAHNOB-HCI and AMIGOS share four stimulus videos. Videos 138 and 58
belong to half~0, and 30 and 80 to half~1, in both datasets. The cohorts
and norms remain dataset-specific. Each checkpoint excludes the videos
of its assigned report trials from training
(Sec.~\ref{sec:pace_exp_setup}).

\paragraph{Task 3.}
We first identify candidate response events from the population-average
physiological response. Let $\mathcal{P}$ denote the set of participants
available for event detection. We define the population response score at
time $t$ as

\begin{equation}
g(t)
=
\frac{1}{|\mathcal{P}|}
\sum_{p\in\mathcal{P}}
\left[
z_p\!\left(\Delta\mathrm{EDA}(t)\right)
+
z_p\!\left(\mathrm{HR}(t)\right)
\right],
\label{eq:population_response_score}
\end{equation}

where $\Delta\mathrm{EDA}(t)$ denotes the EDA change rate. A timestamp is
selected as a candidate event if

\begin{equation}
g(t) > Q_{0.99}^{\mathrm{circ}},
\label{eq:event_threshold}
\end{equation}

where $Q_{0.99}^{\mathrm{circ}}$ is the 99th percentile of the
circular-shift null distribution. Consecutive events are required to be
at least eight seconds apart.

In AVDOS-VR, HR is provided as a device-smoothed temporal average and
cannot be reliably aligned with stimulus events. We therefore use
zygomaticus EMG as the event-detection channel for this dataset.

Items pair a participant with an event and balance correct options
across positions. CASE and MAHNOB-HCI contribute 400 film items, of
which 50 MAHNOB-HCI group~0 items are reserved for development.
CEAP-360VR and AVDOS-VR each contribute 200 held-out items, from
seven and ten group events respectively. The 750 reporting items
span 35 correct stimuli from
CASE, MAHNOB-HCI, CEAP-360VR, and AVDOS-VR (6, 14, 5, and 10).

\section{Evaluation}
\label{sec:evaluation}

This section investigates four research questions: whether PhysioToM can
distinguish individual-level empathy from context-level empathy (RQ1);
whether current MLLMs can interpret physiological signals and understand
the target individual through both empathic reasoning and affective
attribution (RQ2); which information sources drive models' empathic
judgments (RQ3); and whether model training and reasoning interventions
can improve empathic accuracy (RQ4).

\paragraph{Models, Inputs, and Evaluation Protocol}
Table~\ref{tab:zero_shot_results} lists the 18 models. All use constrained
outputs and zero decoding temperature. Track~B tests context alone,
context with physiology, and context with physiology and rating history.
Track~A adds the norm to the two physiology conditions. Qwen3-8B~\cite{yang2025qwen3} uses
textual context as the text-only control.

\paragraph{Statistical Analysis}
We bootstrap questions in Task~1 and stimulus clips in Task~2
(1,000--2,000 replicates)~\cite{efron1979bootstrap}. For Task~3, we use 1,000 replicates of the
35 correct-stimulus clusters~\cite{field2007clustered}, resampling the same items for each paired
comparison. A separate power analysis uses 2,000 replicates of the paired
template--MiniCPM-V difference on the same 750 items. Seeds 0 and 1
both give a bootstrap standard error of 0.035. At two-sided
$\alpha=0.05$ and 80\% power, this implies a minimum detectable gain
of approximately 0.10, or an accuracy near 0.373 relative to the
MiniCPM-V baseline. Each significance claim uses its own paired
confidence interval.

\begin{table*}[t]
    \centering
    \caption{
        Zero-shot results on the three PhysioToM tasks.
    }
    \label{tab:zero_shot_results}
    \setlength{\tabcolsep}{3.4pt}
    \renewcommand{\arraystretch}{1.12}
    \scriptsize

    \begin{tabularx}{\textwidth}{
        @{}
        >{\raggedright\arraybackslash}X
        c c c c c c c
        @{}
    }
        \toprule
        \multirow{2}{*}{\textbf{Model}}
        & \multicolumn{2}{c}{\textbf{Task 1}}
        & \multicolumn{2}{c}{\textbf{Task 2}}
        & \multicolumn{3}{c}{\textbf{Task 3: Q1 Attribution}} \\
        \cmidrule(lr){2-3}
        \cmidrule(lr){4-5}
        \cmidrule(l){6-8}

        & \makecell{\textbf{1a Perception}\\\textbf{(Text)}}
        & \makecell{\textbf{1c Affective}\\\textbf{Inference}}
        & \makecell{\textbf{Valence}\\$C \rightarrow C+P$}
        & \makecell{\textbf{Arousal}\\$C \rightarrow C+P$}
        & \textbf{Original}
        & \textbf{VR}
        & \textbf{Combined} \\
        \midrule

        Qwen3-8B (text only) \cite{yang2025qwen3}
        & 0.482 & 0.349
        & 0.638 $\rightarrow$ 0.633
        & 0.587 $\rightarrow$ 0.519
        & 0.243 & 0.250 & 0.247 \\

        Qwen3-VL-8B \cite{bai2025qwen3vl}
        & 0.543 & 0.350
        & 0.784 $\rightarrow$ 0.779
        & 0.595 $\rightarrow$ 0.561
        & 0.266 & 0.220 & 0.241 \\

        Qwen3.5-9B \cite{qwen2026qwen35}
        & 0.657 & 0.399
        & 0.798 $\rightarrow$ 0.784
        & 0.646 $\rightarrow$ \textbf{0.624}
        & 0.269 & 0.248 & 0.257 \\

        InternVL3.5-8B \cite{wang2025internvl35}
        & 0.608 & 0.365
        & 0.719 $\rightarrow$ 0.734
        & 0.552 $\rightarrow$ 0.517
        & 0.220 & 0.223 & 0.221 \\

        Gemma-4-E4B \cite{gemmateam2026gemma4}
        & 0.568 & 0.371
        & 0.750 $\rightarrow$ 0.747
        & 0.630 $\rightarrow$ 0.587
        & 0.249 & 0.225 & 0.236 \\

        Gemma-4-12B \cite{gemmateam2026gemma4}
        & 0.714 & 0.394
        & \textbf{0.832} $\rightarrow$ 0.738
        & 0.634 $\rightarrow$ 0.567
        & 0.243 & 0.245 & 0.244 \\

        Gemma-4-26B-A4B \cite{gemmateam2026gemma4}
        & 0.723 & 0.384
        & 0.769 $\rightarrow$ 0.784
        & 0.644 $\rightarrow$ 0.564
        & 0.249 & 0.248 & 0.248 \\

        Mistral-Small-3.2-24B \cite{mistralai2025small32}
        & 0.674 & 0.365
        & 0.819 $\rightarrow$ \textbf{0.818}
        & 0.612 $\rightarrow$ 0.602
        & 0.271 & 0.230 & 0.249 \\

        MiniCPM-V-4.7-35B-A3B \cite{openbmb2026minicpmv47}
        & 0.757 & 0.375
        & 0.809 $\rightarrow$ 0.754
        & 0.643 $\rightarrow$ 0.566
        & \textbf{0.300} & 0.250 & \textbf{0.273} \\

        Qwen3.8-27B \cite{qwen2026qwen3827b}
        & 0.787 & \textbf{0.422}
        & 0.826 $\rightarrow$ 0.766
        & 0.600 $\rightarrow$ 0.496
        & 0.277 & 0.263 & 0.269 \\

        Gemma-4-31B \cite{gemmateam2026gemma4}
        & \textbf{0.810} & 0.386
        & 0.795 $\rightarrow$ 0.780
        & \textbf{0.663} $\rightarrow$ 0.587
        & 0.249 & \textbf{0.270} & 0.260 \\

        \midrule

        GPT-6.2-sol \cite{openai2026gpt62sol}
        & 0.884 & 0.452
        & 0.841 $\rightarrow$ 0.818
        & 0.672 $\rightarrow$ 0.611
        & 0.306 & 0.285 & 0.295 \\

        Gemini 4 \cite{deepmind2026gemini4}
        & 0.872 & 0.437
        & 0.838 $\rightarrow$ 0.822
        & 0.665 $\rightarrow$ 0.618
        & 0.311 & 0.275 & 0.292 \\

        Claude Sonnet 5.5 \cite{anthropic2026sonnet55}
        & 0.866 & 0.461
        & 0.834 $\rightarrow$ 0.809
        & 0.658 $\rightarrow$ 0.602
        & 0.297 & 0.280 & 0.288 \\

        Qwen3.8-Max \cite{alibaba2026qwen38max}
        & 0.851 & 0.433
        & 0.836 $\rightarrow$ 0.812
        & 0.661 $\rightarrow$ 0.604
        & 0.289 & 0.270 & 0.279 \\

        DeepSeek V4.1 Flash \cite{deepseek2026v41flash}
        & 0.777 & 0.367
        & 0.762 $\rightarrow$ 0.748
        & 0.611 $\rightarrow$ 0.563
        & 0.254 & 0.243 & 0.248 \\

        GLM 5.3 \cite{zai2026glm53}
        & 0.802 & 0.400
        & 0.781 $\rightarrow$ 0.766
        & 0.622 $\rightarrow$ 0.571
        & 0.263 & 0.250 & 0.256 \\

        Kimi K3.1 \cite{moonshotai2026kimik31}
        & 0.838 & 0.412
        & 0.794 $\rightarrow$ 0.779
        & 0.628 $\rightarrow$ 0.580
        & 0.271 & 0.255 & 0.262 \\

        \midrule

        Random
        & 0.346 & 0.320
        & -- & --
        & 0.250 & 0.250 & 0.250 \\

        Reference: typical-viewer norm
        & -- & --
        & 0.824
        & 0.709
        & -- & -- & -- \\

        Reference: other-viewer response template
        & -- & --
        & -- & --
        & 0.446 & 0.323 & 0.380 \\

        \bottomrule
    \end{tabularx}
\end{table*}

\subsection{RQ1: Can PhysioToM Distinguish Individual-Level Empathy
from Context-Level Empathy?}
\label{sec:rq1}

\paragraph{Temporal alignment supports attribution}
Split-half HR and EDA correlations are stronger within stimuli than
across stimuli. The leave-one-viewer-out response template exceeds
chance, with weaker temporal locking in the VR datasets. The template
performs best when the target's trajectory follows the population
response and rarely identifies the stimulus when their correlation is
nonpositive. The timing of the trajectory provides more evidence than
the presence of a local peak.

\paragraph{Population norms dominate aggregate accuracy}
Stimulus identity explains more variation in valence than arousal.
Participant-specific offsets estimated from other clips predict
deviations from the norm, especially for arousal. The typical-viewer
norm is already a strong valence classifier. Disagreements concentrate near the decision boundary, and meaningful
disagreements are scarce. Adding an
estimated participant offset can lower accuracy by moving a correct
norm-based decision across that boundary. The VR data show a similar
pattern. We therefore report accuracy alongside disagreement-subset
accuracy, individual correlation, and FD.

\subsection{RQ2: Can MLLMs Interpret Physiological Signals for
Individual-Level Affective Reasoning and Emotion Attribution?}
\label{sec:rq2}

\paragraph{Signal perception and affect inference}
Larger models generally read numerical physiological sequences more
accurately. Physiology-only affective inference remains close to
chance, including in the supervised comparison on MAHNOB-HCI.
Counterfactual edits reveal inconsistent physiological interpretations.
Models often rate a window as more pleasant after inserting a skin
conductance response and respond inconsistently to changes in
corrugator activity.

\paragraph{Physiology in context}
Adding physiological readings reduces arousal accuracy for all
open-weight models in Track~B without history and usually lowers
valence accuracy (Table~\ref{tab:zero_shot_results}). Discrete
emotion accuracy also falls, FD rises, and individual correlation
remains weak. The arousal decline replicates on held-out VR data.
On CEAP-360VR, context alone often reproduces the population norm
across all viewers of a clip.

\paragraph{Stimulus attribution}
Open-weight accuracy on Q1 is near chance. The other-viewer response
template outperforms the best open-weight model in the paired
comparison (Supplementary Table~S2). The majority-class reference remains competitive on Q2. Qwen3.8-27B predicts affect more accurately
when it matches the excerpt in Q1, an association that can also
reflect differences in item difficulty.

\paragraph{Proprietary and API models}
These models reproduce the open-weight pattern of stronger signal
perception than affective inference. Proprietary models also lose
arousal accuracy when given physiological readings and trail the
other-viewer template in attribution.

\subsection{RQ3: Which Cues Drive Models' Empathic Judgments?}
\label{sec:rq3}

\paragraph{Signal representation}
Vision models read numerical sequences more accurately than line
plots. Oracle readings yield modest gains in affective inference.
They bring arousal comparisons close to the rule-based and supervised
references, while valence prediction still trails the facial EMG rule.

\paragraph{Facial EMG}
Adding facial EMG and HR in AVDOS-VR increases individual valence
correlation without a detectable change in binary accuracy. The
increase in correlation does not recur on CEAP-360VR, which lacks
facial EMG. This pattern is consistent with the valence cue identified
by the facial EMG rule in Task~1.

\paragraph{Rating history and population norms}
Rating history increases individual correlation. Without the
current-stimulus norm, it reduces valence and emotion accuracy.
The VR results reproduce the valence trade-off and show gains in both
valence accuracy and correlation when the norm is available. The norm
itself produces a small improvement concentrated near the class
boundary. For most clips, revisions apply to every viewer or to none,
indicating a shared correction at the stimulus level.

\paragraph{Normalization of physiological evidence}
We adapt HypoKFS~\cite{hu2026hypokfs} to test how Qwen3.8-27B integrates physiological
changes. The model proposes affective hypotheses from eight frames.
On uncertain trials it retrieves diagnostic frames from moments with
and without a physiological response for up to two rounds, then
revises its prediction. The reference uses the same retrieval
procedure with physiology withheld. Table~\ref{tab:physio_retrieval}
reports differences from the reference using clip-bootstrap intervals.

\begin{table}[t]
    \centering
    \caption{Arousal accuracy.}
    \label{tab:physio_retrieval}
    \setlength{\tabcolsep}{1.4pt}
    \renewcommand{\arraystretch}{1.12}
    \scriptsize

    \begin{tabularx}{\columnwidth}{
        @{}
        >{\raggedright\arraybackslash}X
        c c c c
        @{}
    }
        \toprule
        \textbf{Physiological input}
        & \makecell{\textbf{B}\\$k=0$}
        & \makecell{\textbf{B}\\$k=\mathrm{all}$}
        & \makecell{\textbf{A}\\$k=0$}
        & \makecell{\textbf{A}\\$k=\mathrm{all}$} \\
        \midrule

        No physiology
        & 0.689
        & 0.676
        & 0.722
        & 0.760 \\

        Frame labels,
        trial-normalized
        & \makecell[c]{$-0.045$\\[-1pt]
          {\tiny $[-0.097,-0.003]$}}
        & $-0.026$
        & \makecell[c]{$-0.069$\\[-1pt]
          {\tiny $[-0.136,-0.010]$}}
        & $-0.034$ \\

        Frame labels,
        person-normalized
        & $-0.019$
        & $-0.015$
        & $-0.036$
        & \makecell[c]{$-0.032$\\[-1pt]
          {\tiny $[-0.064,-0.001]$}} \\

        Physiology-based
        frame selection only
        & $-0.022$
        & $+0.008$
        & $-0.001$
        & $+0.003$ \\

        \bottomrule
    \end{tabularx}
\end{table}

Trial-level normalization labels nearly every trial as having a
strong response. The model reads these relative peaks as evidence of
high absolute arousal, overpredicting high arousal in CASE.
Within-participant normalization preserves more information about
self-reported arousal and attenuates the drop in accuracy. Using
physiology for frame selection alone changes accuracy little.

\paragraph{Visual and option-position cues}
Models frequently select the most visually intense candidate, even
though visual intensity poorly predicts the correct excerpt.
Physiological readings rarely change those choices. Providing oracle
readings or expected response timing leaves attribution near chance.
Some models also favor a fixed answer position on VR items.

\subsection{RQ4: Can Training and Reasoning Interventions Improve
Empathic Accuracy?}
\label{sec:rq4}

\paragraph{Score-supervised physiological tokens}
We train a physiological encoder and projection layer against
self-reported ratings, with tokens placed after context in frozen
Qwen3.8-27B. Each setting uses about 840 training samples, holding out
test participants and clips. The system trails both the best
zero-shot model and the keyframe reasoner $R_0$ across settings.

Swapping in another viewer's physiology on the same clip changes
ratings far less than zeroing the tokens. The tokens vary little
across viewers and stimuli, and an auxiliary prediction head barely
correlates with rating deviations. This pattern is consistent with
the encoder learning a nearly constant prompt vector. Ridge
regression recovers within-person rankings from physiology, with
little incremental signal once stimulus context is provided for
held-out participants and clips. Supplementary Table~S3 reports
these measurements and the other model diagnostics.

\section{Method}
\label{sec:pace}

PACE uses physiological cues to propose compatible emotions, stimulus
context to narrow the set, and participant-specific evidence to choose
a response. Training combines supervised fine-tuning (SFT) with Group
Relative Policy Optimization (GRPO)~\cite{shao2024deepseekmath}.

\begin{figure*}[t]
    \centering
    \includegraphics[width=\textwidth]{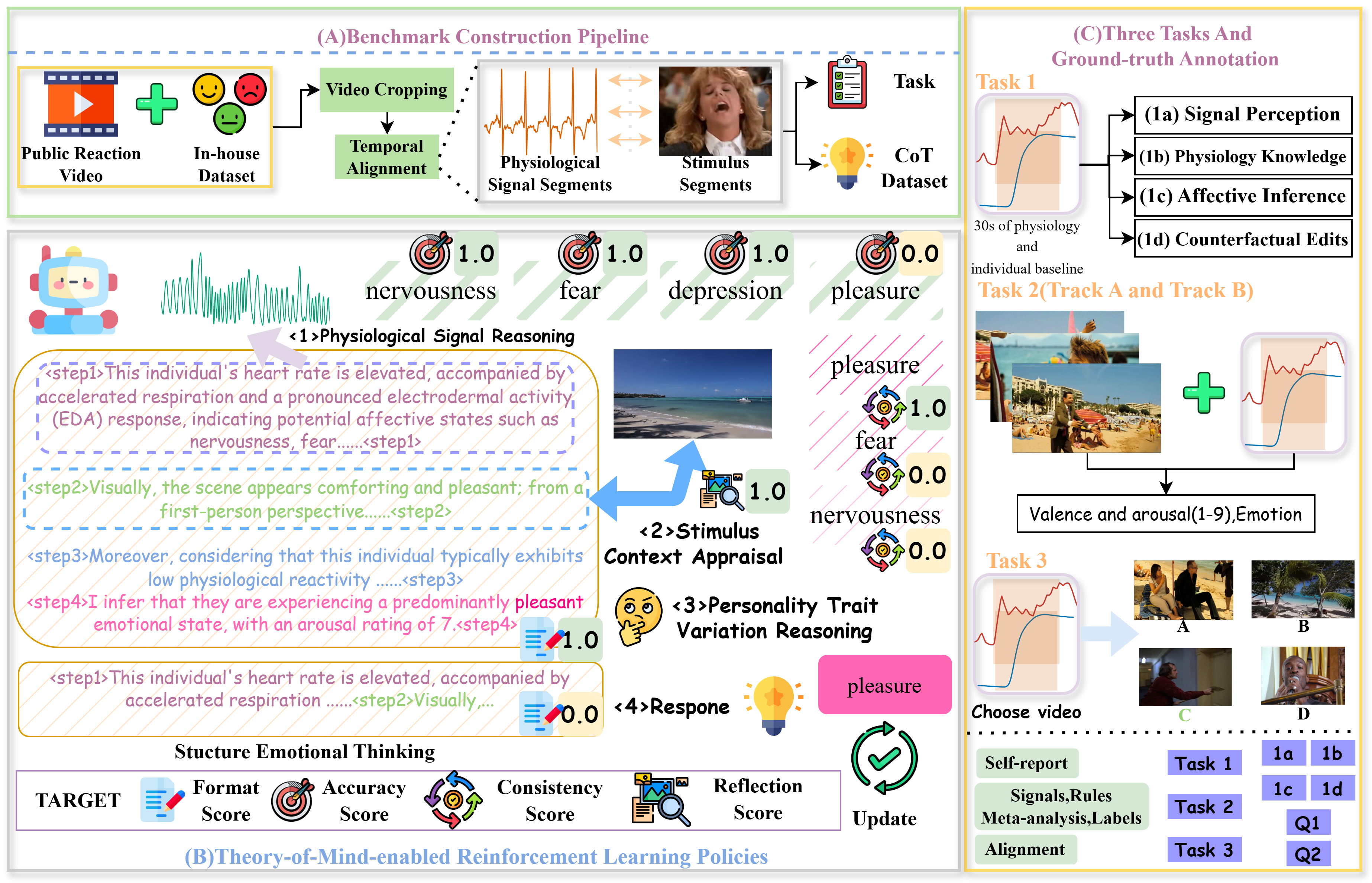}
    \caption{Overview of our proposed framework. (A) The construction pipeline of our benchmark dataset. (B) The detailed workflow of our PACE method. (C) Downstream tasks and their corresponding ground-truth sources.}
    \label{fig:benchmark_tasks}
\end{figure*}

\subsection{Inputs and Four-Step Reasoning}
\label{sec:pace_reasoning}

PACE receives stimulus context $C_s$ (eight timestamped frames and an
available title), baseline-relative readings $\widetilde{R}(x_{p,s})$,
and rating history $H_p^k$ when available. Track~A supplies the
typical-viewer norm $n_s^{-p}$, and Track~B estimates it from context.
The candidate space $\mathcal{E}$ uses the dataset's emotion labels,
or the four valence--arousal quadrants for datasets with ratings alone.
The model receives all available inputs before generating the ordered
fields in Fig.~\ref{fig:benchmark_tasks}. The first field's supervision is
derived from physiology.

\paragraph{Physiological observation
(\texttt{\textless{}step1\textgreater{}})}
The model describes baseline-relative changes and timestamps salient
events in the available HR, EDA, and facial EMG readings. It proposes
$\widehat{\mathcal{E}}_1$ and retains all of $\mathcal{E}$ for a
near-baseline response.

\paragraph{Contextual filtering
(\texttt{\textless{}step2\textgreater{}})}
The model estimates a typical-viewer arousal rating and a
context-compatible set $\widehat{\mathcal{E}}_S$ from the frames
and available norm. It generates
$\widehat{\mathcal{E}}_2=\widehat{\mathcal{E}}_1\cap\widehat{\mathcal{E}}_S$.
For an empty intersection it flags the conflict and uses
$\widehat{\mathcal{E}}_S$. Training rewards verify both rules.

\paragraph{Perspective taking
(\texttt{\textless{}step3\textgreater{}})}
The model localizes a plausible eliciting event when frames permit,
compares the participant's arousal with the reference using their
response and available history, and selects an emotion from the
retained candidates.

\paragraph{Answer generation
(\texttt{\textless{}step4\textgreater{}})}
The final JSON reports the selected emotion and valence and arousal
ratings on the 1--9 scale, with arousal following the predicted
direction of deviation.


\subsection{Two-Stage Training}
\label{sec:pace_training}

\paragraph{Supervised fine-tuning}
Signal processing supplies the physiological-state labels, and training
self-reports estimate the corresponding emotion sets. Other viewers'
reports define context-compatible sets and the leave-one-out norm.
Arousal deviations of at least $+1$ or at most $-1$ indicate higher
or lower arousal, respectively. Intermediate values indicate similar
arousal. The participant's report supplies the final target.

The physiology-only threshold targets at least 95\% training label
coverage. The contextual frequency threshold is 0.15. Coverage requires
including a reported label, and we also report coverage after filtering.
We exclude demonstrations that require a label missing from the retained
set, verify the remaining fields, and fine-tune with LoRA~\cite{hu2022lora}.

Temporal targets use detected group events from CASE and MAHNOB-HCI.
We sample eight frames uniformly across the clip from a
one-frame-per-second stream. The final 30-second physiological window
typically contains two or three sampled frames, so the timing score
uses the sampled-frame resolution.

\paragraph{Group relative policy optimization}
GRPO updates the SFT model using group-relative rewards on sampled
outputs and the frozen SFT checkpoint as the reference policy.
The total reward is

\begin{equation}
\begin{aligned}
R ={}& R_{\mathrm{acc}} + 0.7R_{\mathrm{fmt}} \\
     &+ 0.5R_{\mathrm{con}} + 0.3R_{\mathrm{ref}}.
\end{aligned}
\label{eq:pace_total_reward}
\end{equation}

\paragraph{Accuracy reward}
Let $\mathcal{Y}$ be the reported emotion set, or the quadrant defined
by the reported valence and arousal, and let $\hat e$ be the predicted
category. With $c(u)=\mathbf{1}[u\geq5]$, each rating score averages
binary correctness and normalized rating accuracy.

\begin{equation}
\begin{aligned}
R_d ={}&
\tfrac{1}{2}\mathbf{1}[c(\hat y^d)=c(y^d)] \\
&+\tfrac{1}{2}\left(1-\frac{|\hat y^d-y^d|}{8}\right).
\end{aligned}
\label{eq:pace_rating_reward}
\end{equation}
The accuracy reward averages the category score with the valence
and arousal scores:
\begin{equation}
R_{\mathrm{acc}}
=\frac{\mathbf{1}[\hat e\in\mathcal{Y}]+R_V+R_A}{3}.
\label{eq:pace_accuracy_reward}
\end{equation}

\paragraph{Format reward}
Let $\mathcal{F}$ indicate ordered tags, parseable candidate sets,
and a valid final JSON answer. The format reward combines schema
compliance and intermediate correctness.

\begin{equation}
\begin{aligned}
R_{\mathrm{schema}} &= \mathbf{1}[\mathcal{F}],\\
R_{\mathrm{fmt}}
&=\frac{0.2R_{\mathrm{schema}}+0.5R_{\mathrm{step}}}{0.7}.
\end{aligned}
\label{eq:pace_process_reward}
\end{equation}

Let $J$ denote Jaccard similarity and let the superscript $\ast$
denote a supervision target. The intermediate scores are
\begin{equation}
\begin{aligned}
r_{\mathrm{body}}
  &= \tfrac{1}{2}\mathbf{1}[\hat b=b^{\ast}]
     +\tfrac{1}{2}J(\widehat{\mathcal{E}}_1,
                   \mathcal{E}_1^{\ast}),\\
r_{\mathrm{scene}}
  &= J(\widehat{\mathcal{E}}_2,\mathcal{E}_2^{\ast}),\\
r_{\mathrm{dev}}
  &= \mathbf{1}[\hat d=d^{\ast}],\\
r_{\mathrm{time}}
  &=
  \begin{cases}
    \mathbf{1}[|\hat m-m^{\ast}|\leq 1],
      & \text{if }m^{\ast}\text{ is available},\\
    0, & \text{otherwise}.
  \end{cases}
\end{aligned}
\label{eq:pace_intermediate_scores}
\end{equation}
Here, $\hat m$ and $m^{\ast}$ are frame indices. With
$\delta_m=\mathbf{1}[m^{\ast}\text{ is available}]$, we average
the applicable scores:
\begin{equation}
R_{\mathrm{step}}
=\frac{r_{\mathrm{body}}+r_{\mathrm{scene}}
       +r_{\mathrm{dev}}+r_{\mathrm{time}}}{3+\delta_m}.
\label{eq:pace_step_reward}
\end{equation}

\paragraph{Consistency reward}
Let $\mathcal{C}$ indicate that filtering and fallback are valid,
the selected label belongs to the retained set and matches the
final label, and the ratings agree with that label and the
predicted direction of deviation.

\begin{equation}
R_{\mathrm{con}}=0.1+0.9\,\mathbf{1}[\mathcal{C}].
\label{eq:pace_consistency_reward}
\end{equation}

\paragraph{Reflection reward}
The frozen reference model checks the contextual description against
the frames to obtain $v_{\mathrm{scene}}$ and infers $\tilde e$ from
the first three fields. The reward checks that emotion against the
participant's report.

\begin{equation}
\begin{aligned}
R_{\mathrm{ref}}
={}&\tfrac{1}{2}\mathbf{1}[v_{\mathrm{scene}}=\text{Yes}]\\
   &+\tfrac{1}{2}\mathbf{1}[\tilde e\in\mathcal{Y}].
\end{aligned}
\label{eq:pace_reflection_reward}
\end{equation}

At inference we score the final \texttt{\textless{}step4\textgreater{}}
field.

\subsection{Experimental Setup}
\label{sec:pace_exp_setup}

\paragraph{Implementation and training}
We adapt Qwen3-VL-8B~\cite{bai2025qwen3vl} with LoRA rank 16. SFT runs for two epochs with
learning rate $10^{-5}$. GRPO uses learning rate $10^{-6}$, group size
$G=8$, KL weight $\beta=0.04$, and clipping $\epsilon=0.2$. The frozen
SFT policy supplies the KL reference and reflection scores. We calibrate
$\tau_1$ to at least 95\% training recall within each fold and set
$\tau_2=0.15$. The pooled diagnostic uses $\tau_1=0.06$.

\paragraph{Data and splits}
Checkpoint $f=2g+h$ holds out participant group $g$ and stimulus half
$h$. It trains on non-report rows from other groups and the opposite
half, then evaluates its report cell. Each fold has
660--769 eligible rows before candidate exclusions (480 DEAP,
174--180 AMIGOS, 0 or 68 MAHNOB-HCI, and 0--46 CASE). Of the 136
MAHNOB-HCI group~0 development rows, the 68 from the held-out half
form the selection set. The opposite half is eligible for training
only for checkpoints 2--7.

\paragraph{Fold-isolated auxiliary supervision}
Each fold estimates training norms, rating histories and associated
peer averages, candidate targets, and physiology compatibility
from its eligible rows. Arousal deviation targets use these training
norms. Evaluation in Track~A receives the benchmark's leave-one-out
norm. The $k=0$ setting omits rating history and uses the same
physiological calibration.

\paragraph{Baselines and metrics}
We compare the zero-shot models, four-step prompting, generic GRPO,
and SFT-only PACE in the two tracks with and without rating history.
We micro-average over trials and folds. The film set has 729 trials,
with 549 emotion labels and 123 emotion disagreements. The 1,366 VR
trials use fixed parameters.

Empty outputs, invalid JSON, unsupported emotion labels, and
out-of-range ratings count as missing. For accuracy and FD, missing
ratings are scored as 5 and missing emotions as incorrect. A missing
emotion also counts as an erroneous deviation. Both metrics retain
missing rows in their denominator. Emotion accuracy requires at
least 90\% valid emotion outputs. Individual correlation uses
parseable rows.

\subsection{Main Results}
\label{sec:pace_main_results}

\begin{table}[t]
  \centering
  \caption{Valence and arousal accuracy. 
  }
  \label{tab:pace_main_results}
  \scriptsize
  \setlength{\tabcolsep}{1.5pt}
  \renewcommand{\arraystretch}{1.12}
  \begin{tabularx}{\columnwidth}{@{}Ycccc@{}}
    \toprule
    System & \Bzero & \Ball & \Azero & \Aall \\
    \midrule
    Best of 18 models & \trialpair{0.837}{0.675} & \trialpair{0.807}{0.708} & \trialpair{0.855}{0.713} & \trialpair{0.860}{0.741} \\
    Four-step prompting & \trialpair{0.829}{0.664} & \trialpair{0.781}{0.702} & \trialpair{0.850}{0.716} & \trialpair{0.857}{0.748} \\
    Generic GRPO & \trialpair{0.831}{0.684} & \trialpair{0.801}{0.709} & \trialpair{0.853}{0.722} & \trialpair{0.861}{0.765} \\
    PACE (SFT only) & \trialpair{0.812}{0.684} & \trialpair{0.781}{0.704} & \trialpair{0.840}{0.706} & \trialpair{0.852}{0.743} \\
    PACE (SFT + GRPO) & \textbf{\trialpair{0.840}{0.701}} & \textbf{\trialpair{0.809}{0.722}} & \textbf{\trialpair{0.857}{0.739}} & \textbf{\trialpair{0.868}{0.789}} \\
    \bottomrule
  \end{tabularx}
\end{table}

\paragraph{Valence and arousal}
PACE's paired accuracy gains over the selected references have
intervals spanning zero (Table~\ref{tab:pace_main_results}).
Individual arousal correlation increases most in settings that omit
rating history, where physiology supplies the participant-specific
input.

\begin{table}[t]
  \centering
  \caption{Discrete emotion prediction. 
  }
  \label{tab:pace_emotion_results}
  \scriptsize
  \setlength{\tabcolsep}{2.5pt}
  \renewcommand{\arraystretch}{1.24}
  \begin{tabularx}{\columnwidth}{@{}Ycccc@{}}
    \toprule
    System & \Bzero & \Ball & \Azero & \Aall \\
    \midrule
    Typical-viewer norm & -- & -- & \trialscores{0.776}{0/0} & \trialscores{0.776}{0/0} \\
    Mean of 18 models & 0.529 & 0.436 & 0.674 & 0.629 \\
    Best of 18 models & \trialscores{0.667}{0.098/0.177} & \trialscores{0.625}{0.195/0.244} &
      \trialscores{0.774}{0.016/0.013} & \trialscores{0.745}{0.073/0.069} \\
    PACE & \trialscores{0.698}{0.106/0.149} & \trialscores{0.678}{0.171/0.184} &
      \trialscores{0.785}{0.073/0.015} & \trialscores{0.774}{0.106/0.047} \\
    \bottomrule
  \end{tabularx}
\end{table}

\paragraph{Discrete emotions}
PACE improves the point estimate in every setting
(Table~\ref{tab:pace_emotion_results}). The paired intervals exclude
zero in both Track~B settings and in Track~A with rating history
(Supplementary Table~S2). Without history in Track~A, PACE improves
disagreement accuracy over the strongest zero-shot model with little
change in FD. In Track~B, history reduces emotion accuracy for both
PACE and the strongest zero-shot reference.

\begin{table}[t]
  \centering
  \caption{Individual differentiation in arousal prediction. 
  }
  \label{tab:pace_arousal_diagnostics}
  \scriptsize
  \setlength{\tabcolsep}{2pt}
  \renewcommand{\arraystretch}{1.27}
  \begin{tabularx}{\columnwidth}{@{}Ycccc@{}}
    \toprule
    System & \Bzero & \Ball & \Azero & \Aall \\
    \midrule
    Mean of 18 models &
      \trialscores{0.592/0.428}{0.246/$+0.05$} & \trialscores{0.619/0.587}{0.264/$+0.24$} &
      \trialscores{0.650/0.316}{0.157/$+0.04$} & \trialscores{0.705/0.490}{0.151/$+0.31$} \\
    Best of 18 models &
      \trialscores{0.675/0.364}{0.145/$+0.04$} & \trialscores{0.708/0.495}{0.150/$+0.32$} &
      \trialscores{0.713/0.160}{0.049/0.00} & \trialscores{0.741/0.325}{0.069/$+0.27$} \\
    PACE &
      \trialscores{0.701/0.379}{0.123/$+0.22$} & \trialscores{0.722/0.534}{0.147/$+0.42$} &
      \trialscores{0.739/0.262}{0.052/$+0.21$} & \trialscores{0.789/0.403}{0.043/$+0.39$} \\
    PACE, physiology swap &
      \trialscores{0.679/0.350}{0.137/$+0.04$} & \trialscores{0.711/0.495}{0.147/$+0.31$} &
      \trialscores{0.715/0.170}{0.051/$+0.00$} & \trialscores{0.745/0.335}{0.067/$+0.25$} \\
    PACE, history swap & -- & \trialscores{0.690/0.379}{0.134/$+0.14$} & -- &
      \trialscores{0.704/0.311}{0.102/$+0.16$} \\
    \bottomrule
  \end{tabularx}
\end{table}

\paragraph{Substituting individual evidence}
Replacing physiology with another viewer's readings for the same
stimulus lowers individual correlation in every setting
(Table~\ref{tab:pace_arousal_diagnostics}). Replacing rating history
also lowers correlation. With norm and history in Track~A, PACE
corrects more disagreements than the strongest zero-shot model and
reduces erroneous deviations.

\subsection{Candidate Sets and Intermediate Reasoning}
\label{sec:pace_intermediate_eval}

We evaluate candidate-set coverage and size on the 549 trials with
discrete emotion labels. To define the physiological state, we average
the within-participant $z$-scores for heart rate and electrodermal
activity. Values above 0.5 and below $-0.5$ are classified as high and
low, respectively, and values in between as near baseline. Coverage is
the fraction of trials for which the candidate set contains at least
one self-reported label.

\begin{table}[t]
  \centering
  \caption{Coverage and size of programmatically constructed candidate
  sets and selection baselines. 
  }
  \label{tab:pace_candidate_coverage}
  \scriptsize
  \setlength{\tabcolsep}{3pt}
  \renewcommand{\arraystretch}{1.14}
  \begin{tabularx}{\columnwidth}{@{}Yccc@{}}
    \toprule
    Set or baseline & Coverage & Size & \shortstack[c]{Disagree.\\coverage} \\
    \midrule
    Physiology, 90\% target ($\tau_1=0.095$) & 0.913 & 5.73 & -- \\
    Physiology, 95\% target ($\tau_1=0.06$) & 0.985 & 6.83 & -- \\
    Context ($\tau_2=0.15$) & 0.885 & 1.89 & 0.488 \\
    Intersection ($\tau_1=0.095$) & 0.811 & 1.75 & 0.463 \\
    Intersection with fallback ($\tau_1=0.06$) & 0.862 & 1.86 & 0.480 \\
    \midrule
    Typical-viewer mode & 0.776 & 1 & 0 \\
    Select by norm frequency & 0.719 & 1 & -- \\
    Select by norm frequency $\times$ body-conditioned probability & 0.679 & 1 & -- \\
    \bottomrule
  \end{tabularx}
\end{table}

\paragraph{Coverage and set size}
Physiology retains a broad candidate set, and context performs most
of the narrowing (Table~\ref{tab:pace_candidate_coverage}). The
stricter threshold reduces both set size and coverage. Context
selection by norm frequency outperforms the simple product of norm
and physiology-conditioned frequencies. Pooled AMIGOS calibration
coverage is in-sample, and SFT excludes demonstrations whose
filtered set omits all self-reported labels.

\paragraph{Intermediate output quality}
PACE improves timing and consistency over four-step prompting,
with smaller changes in deviation classification (Supplementary
Section~S1).

\subsection{Ablation Studies}
\label{sec:pace_ablation}

\begin{table}[t]
  \centering
  \caption{Reasoning-chain ablations with individual rating history
  ($k=\mathrm{all}$).
  }
  \label{tab:pace_chain_ablation}
  \scriptsize
  \setlength{\tabcolsep}{2pt}
  \renewcommand{\arraystretch}{1.14}
  \begin{tabularx}{\columnwidth}{@{}Ycccccc@{}}
    \toprule
    & \multicolumn{2}{c}{Track B} & \multicolumn{4}{c}{Track A} \\
    \cmidrule(lr){2-3}\cmidrule(l){4-7}
    Variant & V & Arou. & Arou. & FD & $r$ & Emo. \\
    \midrule
    Context first & 0.808 & 0.717 & 0.781 & 0.045 & $+0.36$ & 0.765 \\
    Physiology first, one label & 0.771 & 0.701 & 0.733 & 0.118 & $+0.43$ & 0.703 \\
    Physiology first, 90\% target & 0.807 & 0.716 & 0.783 & 0.044 & $+0.37$ & 0.749 \\
    No trigger timing & 0.808 & 0.719 & 0.783 & 0.045 & $+0.36$ & 0.769 \\
    No perspective taking & 0.805 & 0.709 & 0.774 & 0.040 & $+0.27$ & 0.758 \\
    Full PACE & 0.809 & 0.722 & 0.789 & 0.043 & $+0.39$ & 0.774 \\
    \bottomrule
  \end{tabularx}
\end{table}

\paragraph{Reasoning order and candidate sets}
Selecting a single label from physiology early raises individual
correlation at the cost of more false deviations and lower accuracy
(Table~\ref{tab:pace_chain_ablation}). Harder physiological filtering
also reduces coverage and emotion accuracy. Both perspective taking
and event timing contribute to individual correlation, which is
higher with PACE's physiology-first ordering than with the
context-first variant.

\begin{table}[t]
  \centering
  \caption{Training-stage and reward ablations with $k=\mathrm{all}$.
  }
  \label{tab:pace_reward_ablation}
  \scriptsize
  \setlength{\tabcolsep}{2pt}
  \renewcommand{\arraystretch}{1.14}
  \begin{tabularx}{\columnwidth}{@{}Ycccccc@{}}
    \toprule
    Setting & \shortstack[c]{Arou.\\A} & \shortstack[c]{Arou.\\B} & FD & $r$ &
      \shortstack[c]{Emo.\\A} & \shortstack[c]{Un-\\parsed} \\
    \midrule
    SFT only & 0.743 & 0.704 & 0.086 & $+0.33$ & 0.738 & 0.5\% (4) \\
    GRPO from base model & 0.752 & 0.700 & 0.078 & $+0.31$ & 0.741 & 9.7\% (71) \\
    \midrule
    $R_{\mathrm{schema}}+R_{\mathrm{acc}}$ & 0.775 & 0.711 & 0.043 & $+0.28$ & 0.760 & 0.4\% (3) \\
    $+\,R_{\mathrm{con}}$ & 0.779 & 0.715 & 0.044 & $+0.33$ & 0.765 & 0.3\% (2) \\
    $+\,R_{\mathrm{step}}$ & 0.785 & 0.719 & 0.043 & $+0.37$ & 0.769 & 0.3\% (2) \\
    $+\,R_{\mathrm{ref}}$ (full PACE) & 0.789 & 0.722 & 0.043 & $+0.39$ & 0.774 & 0.1\% (1) \\
    \midrule
    Reflection: scene only & 0.786 & 0.720 & 0.043 & $+0.37$ & 0.770 & 0.1\% (1) \\
    Reflection: inference only & 0.787 & 0.720 & 0.043 & $+0.38$ & 0.772 & 0.1\% (1) \\
    Full PACE without $R_{\mathrm{schema}}$ & 0.748 & 0.689 & 0.071 & $+0.40$ & 0.729 & 13.4\% (98) \\
    \bottomrule
  \end{tabularx}
\end{table}

\paragraph{Training stages and reward components}
Consistency, step verification, and reflection each increase
individual correlation in the cumulative ablation
(Table~\ref{tab:pace_reward_ablation}). Each reflection check alone
comes close to the full configuration. Direct GRPO and removal of
schema compliance produce substantially more unparseable outputs.
Removing schema compliance also reduces accuracy. Correlation is
computed on each variant's parseable subset.

\subsection{Transfer to VR and Stimulus Attribution}
\label{sec:pace_transfer}

\paragraph{VR transfer}
On held-out VR data, PACE's Track~A accuracy gains with history
have paired intervals spanning zero, while both Track~B gains without
history have intervals above zero (Supplementary Table~S2). Individual
valence correlation rises more on AVDOS-VR, which includes facial EMG,
than on CEAP-360VR. The datasets also differ in stimuli,
participants, and sensors.

\paragraph{Stimulus attribution.}
We use the event-localization step of the Task~2-trained PACE model
to score the four Task~3 candidates individually. For each candidate,
the input contains eight frames from that excerpt and readings from
the same 16-second physiological window used in Task~3, including
timestamped events. The prompt contains only the current candidate
and the target participant's physiological readings.

For a film candidate $c$, the checkpoint is indexed by
$f(p,c)=2g(p)+h(c)$, where $g(p)$ is the target's participant group
and $h(c)$ is the half assigned to the candidate's underlying
stimulus. Two excerpts of the same stimulus share a checkpoint.
This rule uses the identity of each candidate and is applied
uniformly across the four options before comparison with the answer
key. The scoring checkpoint excludes the target participant and
candidate stimulus from its training rows.

The 350 film items (200 CASE and 150 MAHNOB-HCI) share their
participant and correct-stimulus identities with Task~2 reporting
trials. These items assess cross-task transfer to held-out
participants and to stimuli held out from their own scoring
checkpoints. Another candidate's checkpoint may have trained on
other viewers' responses to the same stimulus. The holdout applies
to candidate--checkpoint pairs. For the 400 VR items, both datasets
are held out from training. We average each candidate's score
across all eight checkpoints before selecting the answer.

For each candidate $c$, greedy decoding generates the scene and
perspective-taking outputs, tagged
\texttt{\textless{}step2\textgreater{}} and
\texttt{\textless{}step3\textgreater{}} for this task, including a
predicted eliciting moment $\hat m$. In the
\texttt{\textless{}step4\textgreater{}} field, the model answers the
fixed question \textquotedblleft{}Did this excerpt elicit the
participant's physiological response?\textquotedblright{} We compute
the score from the probabilities of the two designated
first-answer tokens for yes and no:
\begin{equation}
s_c=\frac{p(\mathrm{yes})}{p(\mathrm{yes})+p(\mathrm{no})}.
\label{eq:pace_task3_match}
\end{equation}
We round each candidate's final score to four decimal places and
select the highest.
When several candidates share the highest rounded score, we draw
uniformly from those candidates using seed~0. Each item contributes
one prediction to the accuracy calculation.

PACE exceeds the strongest open-weight model in point accuracy, with
a paired interval spanning zero. The response template built from
other viewers remains stronger (Supplementary Table~S2).

\section{Conclusion}
\label{sec:conclusion}

PhysioToM separates physiological perception, individual affect
inference, and temporal stimulus matching using self-reports and
synchronized recordings. Models recognize physiological patterns more
readily than they infer individual affect. Physiology often lowers
zero-shot arousal accuracy when added to context, and stimulus matching
remains difficult.PACE increases individual arousal correlation, and same-stimulus
physiology substitution weakens this gain. The paired intervals for
binary accuracy gains span zero. The combination of disagreement
metrics and input controls helps measure how much predictions depend
on the target participant's physiology.

\end{document}